\documentclass[11pt,letterpaper]{article}
\usepackage[T1]{fontenc}
\usepackage[utf8]{inputenc}
\usepackage{lmodern}
\usepackage[letterpaper,left=1in,right=1in,top=1in,bottom=1in,
            headheight=15pt,headsep=14pt,footskip=29pt]{geometry}
\usepackage{amsmath,amssymb}
\usepackage{graphicx,booktabs,multirow}
\usepackage[table]{xcolor}
\usepackage{microtype}
\usepackage{fancyhdr}
\usepackage{placeins,needspace}
\usepackage[font=small,labelfont=bf,labelsep=period,skip=6pt]{caption}
\usepackage[round,authoryear]{natbib}
\usepackage{xurl}
\usepackage[unicode,bookmarksnumbered]{hyperref}

\definecolor{inkblue}{HTML}{1D486D}
\hypersetup{
  pdftitle={AdaMem: Adaptive Memory Selection and Ordering for LLM Agents via Reinforcement Learning},
  pdfauthor={Xiaolong Sun, Liang Chen},
  pdfsubject={Adaptive memory selection and ordering for large language model agents},
  pdfkeywords={AdaMem, agentic memory, in-context learning, reinforcement learning, SV-GRPO},
  colorlinks=true, linkcolor=inkblue, citecolor=inkblue, urlcolor=inkblue
}
\newcommand{\model}{AdaMem}
\newcommand{\email}[1]{\href{mailto:#1}{\texttt{\small #1}}}
\newcommand{\affiliation}{School of Computer Science and Engineering, Sun Yat-sen University, Guangzhou, China}

\title{AdaMem: Adaptive Memory Selection and Ordering\\
       for LLM Agents via Reinforcement Learning}
\author{Xiaolong Sun\\[-1pt]\email{sunxlong@mail2.sysu.edu.cn}
        \and
        Liang Chen\thanks{Corresponding author.}\\[-1pt]\email{chenliang6@mail.sysu.edu.cn}}
\date{}

\makeatletter
\renewcommand{\@maketitle}{%
  \hrule height 1.15pt
  \vspace{10pt}
  \begingroup\centering
    {\fontsize{17.5}{21.5}\selectfont\bfseries \@title\par}
    \vspace{10pt}\hrule height 0.45pt
    \vspace{12pt}
    {\large\lineskip .5em%
     \begin{tabular}[t]{c}\@author\end{tabular}\par}
    \vspace{5pt}
    {\small\affiliation\par}
  \endgroup
  \vspace{5pt}
}
\makeatother
\begin{document}
\maketitle

\begin{abstract}
\noindent
LLM agents can benefit from reusing information from past interactions, but a limited context budget requires them to select only a small number of memories for each task. Similarity-based retrieval can identify individually relevant entries, yet it does not necessarily yield a useful combination: retrieved memories may be redundant, and their presentation order can affect how the agent uses them. We propose AdaMem, an adaptive memory-selection framework that first retrieves a candidate pool and then uses a trainable Transformer pointer policy to select and order distinct memories for a frozen LLM agent. The selector is trained from downstream task feedback, treating memory composition as a discrete sequential decision problem. To support this learning, we introduce Self-Verification Group Relative Policy Optimization (SV-GRPO), which combines task-success, diversity, and success-gated self-verification rewards. SV-GRPO applies component-wise advantage normalization and adaptively adjusts the aggregation weights according to smoothed within-group reward variation, while preserving the sum of the baseline weights \(\sum_k w_k^0\). We evaluate AdaMem across seven benchmarks covering interactive tasks, question decomposition, logical and mathematical reasoning, knowledge-intensive questions, and code generation. Using Qwen3-32B-Instruct, AdaMem achieves the highest score among the compared methods on all seven benchmarks, including a 54.6\% success rate (SR) on ALFWorld and 87.6\% SARI on BREAK. It also outperforms the listed comparison methods on AIME-25, MMLU-Pro, and LiveCodeBench v5 with additional LLM backbones. Ablation studies examine the contributions of sequential decoding, memory ordering, and SV-GRPO. These results support learning to select and order agent memories from downstream feedback under a constrained context budget.

\end{abstract}

\section{Introduction}

Large language model (LLM) agents increasingly operate over multiple
interactions, tasks, and environments, where solving a new problem may
benefit from retaining and reusing information acquired previously.
Such information can take the form of solved cases, interaction
trajectories, task-specific knowledge, or distilled lessons from past
failures. Agent memory systems make this information available at
inference time, allowing an agent to draw on prior experience without
updating the parameters of its backbone model
\citep{zhong2024memorybank,xu2025mem,zhou2025memento}. However, storing
experience is only part of the problem. An agent must also decide
which memories to use for the current task, since the available context
window is limited and including too many entries can consume tokens
without improving the response.

A common approach is to retrieve memories by lexical or embedding-space
similarity. This provides an efficient way to identify individually
relevant candidates, but individual relevance does not necessarily
produce a useful context as a whole. Several highly similar memories
may repeat the same information, while a complementary memory that
covers a different aspect of the task may be more useful. Moreover,
the usefulness of a memory can depend on which other memories have
already been selected. The order in which examples appear can also
affect how a language model uses them. Thus, memory use under a context
budget is not simply a nearest-neighbor search problem: it involves
selecting a useful combination of memories and arranging them in a
helpful order. Set-aware retrieval methods address some interactions
among examples, while sequence-generation methods explicitly model
ordering \citep{ye2023compositional,yang2024lever}. Yet a practical
agent memory system still needs to learn these choices from their
effects on the downstream task.

We propose \model{}, an adaptive memory-selection framework that learns
to select and order memories for a frozen LLM agent. For each query,
\model{} first retrieves a candidate pool from a memory bank using a
fixed embedding model. A lightweight trainable Transformer pointer
policy then autoregressively decodes a sequence of distinct candidate
indices. The selected memories are placed in the agent's prompt in the
decoded order, so that the policy represents both memory composition
and presentation order explicitly. Restricting selection to a
query-specific candidate pool makes the decision tractable while
allowing the memory bank to grow without changing the selector's output
space. Importantly, the backbone agent remains frozen: the selector is
trained to improve how the agent uses its context rather than to change
the agent's language-model parameters.

Training the selector poses a credit-assignment challenge. The value of
a selected sequence is not directly observable from its indices; it
becomes apparent only after the frozen agent produces an output and that
output is evaluated against the task. We therefore train the selector
with downstream task feedback and introduce Self-Verification Group
Relative Policy Optimization (SV-GRPO), a multi-reward extension of
Group Relative Policy Optimization (GRPO). SV-GRPO combines task-success,
memory-diversity, and self-verification rewards. The self-verification
signal uses the selector's relative trajectory likelihood, but gates
its learning contribution by task success: it provides an additional
signal for successful trajectories that are relatively under-favored
by the current policy, rather than treating likelihood alone as evidence
of task quality. SV-GRPO applies component-wise advantage normalization
within each rollout group and adaptively adjusts the aggregation weights
using smoothed within-group reward variation, while preserving the sum
of the baseline weights \(\sum_k w_k^0\). This design allows multiple objectives to
contribute to policy learning without making the influence of a reward
component depend solely on its raw scale.

We evaluate \model{} on seven benchmarks spanning interactive
household tasks, question decomposition, logical reasoning,
mathematical reasoning, knowledge-intensive questions, and code
generation. With Qwen3-32B-Instruct, \model{} achieves the highest
reported score among the compared methods on all seven benchmarks.
For example, it improves task success on ALFWorld from \(53.2\%\) to
\(54.6\%\), and raises performance on BREAK from \(84.2\%\) to
\(87.6\%\) relative to the strongest listed baselines. We also evaluate
additional language-model backbones on AIME-25, MMLU-Pro, and
LiveCodeBench v5, where \model{} again outperforms the listed
comparison methods. Ablation studies further examine the contribution
of sequential decoding, memory ordering, and the components of
SV-GRPO. Together, these experiments assess both the effectiveness of
learning memory selection from downstream feedback and its applicability
across tasks and model backbones.

The contributions of this work are as follows:
\begin{itemize}
    \item We formulate agent memory use as the selection and ordering of
    a compact sequence from a query-specific candidate pool, and
    introduce \model{}, which uses a trainable Transformer pointer
    policy to make these decisions while keeping the backbone agent
    frozen.

    \item We propose SV-GRPO for training the selector from downstream
    task feedback. It combines task success, diversity, and a
    success-gated self-verification signal, and uses component-wise
    advantage normalization with adaptively adjusted reward weights.

    \item We evaluate the framework across seven benchmarks and multiple
    LLM backbones, and conduct ablations to analyze the effects of
    memory selection, ordering, and the proposed training objective.
\end{itemize}

\section{Related work}

\paragraph{In-context learning and demonstration selection.}
In-context learning (ICL) allows LLMs and vision--language models (VLMs) to adapt to a task by conditioning on a small number of examples, without changing their parameters. Because the available context is limited, performance depends not only on which demonstrations are included but also on their order. The selection problem therefore involves composing a useful set of examples and arranging them within the same finite context, rather than retrieving relevant items without regard to their joint use. Early methods address this problem by retrieving examples according to lexical or embedding-space similarity, typically using pretrained sentence encoders and approximate nearest-neighbor search~\citep{li2024configure}. Later work makes retrieval more task-aware by learning from downstream model feedback, so that the selection criterion can reflect how well retrieved examples support the target task. EPR~\citep{rubin2021learning} and UDR~\citep{Li2023UnifiedDR}, for example, train retrievers with signals from language-model performance, whereas the method of~\citet{hu2022context} optimizes retrieval by comparing target responses with those associated with demonstrations. A complementary line of work models the construction of a demonstration set or sequence more directly. Lever-LM~\citep{yang2024lever} casts selection as sequential generation, although it uses language-model decoding to produce the demonstration indices. For visual ICL, VICL~\citep{zhou2024visual} combines retrieval with reranking; however, reranking a large candidate set with a large model can be computationally costly. SURf~\citep{sun2024surf} uses self-refinement to construct in-context demonstrations, but is less suited to plug-and-play selection with closed-source large vision--language models (LVLMs) such as GPT-4o. Iterative methods have also been proposed to form demonstration sequences that are diverse while remaining correlated with the task~\citep{qin2024context}. In contrast to approaches that generate text to specify examples, \model{} directly decodes an ordered sequence of example indices using a lightweight trainable policy. This separates example composition from natural-language generation and makes the selection and ordering decisions explicit.

\paragraph{Agentic memory.}
The problem of selecting ICL demonstrations is closely related to agentic memory: LLM agents store prior experience and retrieve it for use in later interactions. Early agent frameworks, including ReAct-style prompting and reflection-based pipelines, primarily draw on short-term interaction histories or heuristic self-feedback to guide decisions. Although useful in particular workflows, such approaches generally do not offer a principled means of managing long-term memory at scale. More recent systems provide persistent memory modules for retaining trajectories, plans, intermediate results, or distilled experience. MemoryBank~\citep{zhong2024memorybank}, for instance, incorporates forgetting mechanisms inspired by human memory. A-MEM~\citep{xu2025mem} and MemInsight~\citep{salama2025meminsight} instead examine structured memory representations with explicit insertion, updating, and deletion operations. Other systems distill past experience into reusable rules, guidelines, or workflow fragments, as in ExpeL, AutoGuide, and Agent Workflow Memory~\citep{wang2024agent}. Together, these studies demonstrate the potential of memory to improve agent behavior by making information from earlier interactions available for later decisions. Nevertheless, many existing approaches use static similarity-based retrieval, manually specified memory operations, or unselective accumulation. Under a constrained context budget, these choices can retain redundant entries or return memories with limited relevance, reducing the space available for experience that better matches the current task. Memento~\citep{zhou2025memento} takes a policy-learning approach, formulating memory use as a memory-augmented Markov decision process and learning to select useful cases through online reinforcement learning. Like iterative demonstration-selection methods~\citep{qin2024context}, it conditions case selection on the current query. \model{} also selects from query-retrieved candidates, but formulates composition as reinforced autoregressive decoding of candidate indices. Decoding an ordered sequence in this way represents both which memories are chosen and the order in which they are presented.

\paragraph{Reinforcement learning for reasoning models.}
Reinforcement learning (RL) has become an important approach to improving the reasoning capabilities of large models at inference time. OpenAI's o1~\citep{jaech2024openai} and DeepSeek-R1~\citep{guo2025deepseek} illustrate how RL can encourage self-verification, multi-step exploration, and iterative refinement, supporting strong test-time reasoning. GRPO~\citep{shao2024deepseekmath} has attracted particular interest because it does not require an explicit critic: it estimates advantages by comparing multiple responses sampled for the same prompt. This group-relative comparison can stabilize optimization and reduce variance when rewards are sparse or verifiable, because candidate responses are assessed relative to other samples for the same input. At the same time, important details of proprietary reasoning systems—including reward design, sampling procedures, and hyperparameter settings—are not generally available. This motivates open reproductions as well as further analysis of the underlying algorithms, including the choices that determine how sampled outputs are rewarded and compared. RL is relevant to \model{} for a distinct but related reason: decoding in-context examples is itself a discrete sequential decision problem. The selector must construct a compact, ordered subset, while the usefulness of that sequence is assessed only after the frozen LLM or VLM generates an answer. Thus, the learning signal is tied to the downstream response rather than to index selection in isolation.

Open studies have sought to reproduce and extend RL-based reasoning systems, broadening the investigation of RL for LLMs. Open-Reasoner-Zero~\citep{hu2025open} and Reinforce++~\citep{hu2025reinforce++} offer open-source alternatives to proprietary reasoning pipelines; Reinforce++ also examines critic-free optimization with global advantage normalization as a means of improving training stability. VinePPO~\citep{kazemnejad2024vineppo} investigates credit assignment and value modeling for mathematical reasoning, whereas RLEF~\citep{gehring2024rlef} draws on execution feedback for code generation. DAPO~\citep{yu2025dapo}, building on GRPO~\citep{shao2024deepseekmath}, introduces practical changes intended to address entropy collapse, sparse rewards, and unstable policy updates---issues also reported in efforts to reproduce R1-style training~\citep{zhang2025100}. Within this broader line of work, \model{} uses reinforcement learning to optimize memory-index decoding and employs SV-GRPO. Rather than relying solely on task rewards, SV-GRPO adds a trajectory-likelihood-based self-verification signal whose direction is guided by task success. For multiple reward components, it applies component-wise advantage normalization and adjusts the aggregation weights using smoothed within-group reward variation while preserving the sum of the baseline weights. These choices connect group-relative policy optimization to the task of learning memory selections and their order under a limited context budget. They also distinguish the approach from methods that treat memory retrieval as a standalone similarity-matching step, since both the selected entries and their sequence are optimized with respect to downstream task feedback.

\begin{figure}[!htbp]
\centering
\includegraphics[width=\linewidth]{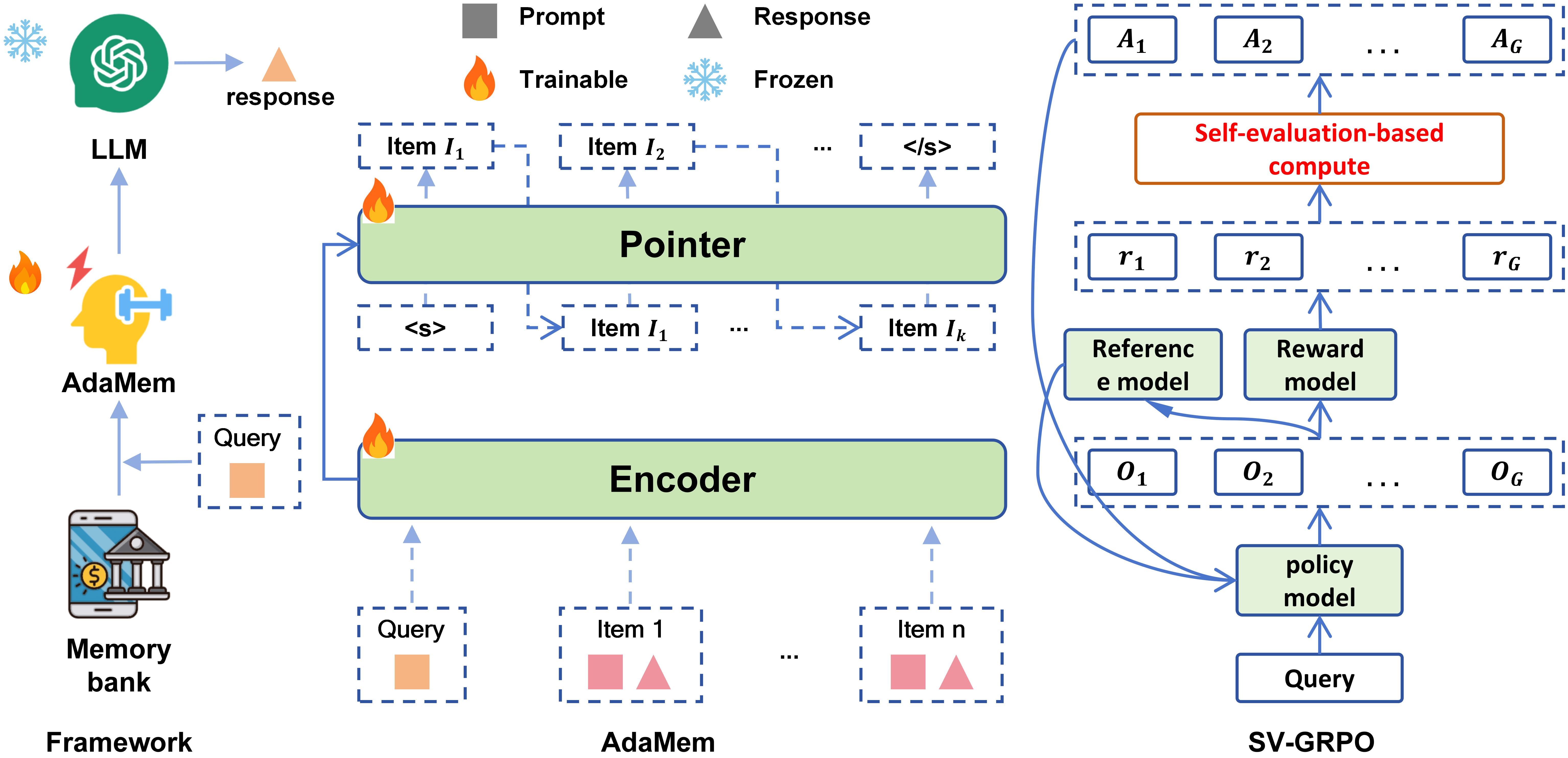}
\caption{
Overview of \model{}. The selector constructs ordered memory sequences from retrieved candidates and is trained with a novel SV-GRPO algorithm. }
\label{fig:framework}
\end{figure}

\section{Method}

\subsection{Task formulation}

For a user task \(T_q\) given as a text query, \model{} selects an ordered
context from a memory bank \(\mathcal{B}=\{b_1,b_2,\ldots,b_N\}\) of \(N\)
entries for an agent \(\mathcal{M}\) with a frozen LLM backbone. Entries
may contain solved cases, external knowledge, or lessons from previous
interactions~\citep{zhou2025memento}. An entry can be represented as
\(b_i=(T_i,R_i)\), where \(T_i\) contains the task input and instruction and
\(R_i\) contains the corresponding target response or reasoning trace. A
frozen embedder \(E\) (BGE-base-en for text~\citep{xiao2024c}) and
Faiss~\citep{douze2025faiss} retrieve the top \(n\) entries under the score
\(r_i=\operatorname{sim}(E(T_q),E(T_i\oplus R_i))\), where
\(\operatorname{sim}\) denotes cosine similarity, to form the candidate
pool \(\mathcal{C}_q=(c_1,\ldots,c_n)\) as in
Eq.~\eqref{eq:workflow_retrieval}; here \(c_u\) denotes the entry at pool
position \(u\) (\(1\leq u\leq n\leq N\)). For
\(1\leq k_{\mathrm{sel}}\leq n\leq N\), the selector \(p_\theta\) decodes
an ordered sequence of \(k_{\mathrm{sel}}\) distinct pool positions,
\(\tau_{1:k_{\mathrm{sel}}}=(\tau_1,\ldots,\tau_{k_{\mathrm{sel}}})\), as
in Eq.~\eqref{eq:workflow_sequence}, with
\(\tau_{<t}=(\tau_1,\ldots,\tau_{t-1})\). A valid sequence contains
\(k_{\mathrm{sel}}\) distinct positions in \(\mathcal{C}_q\), not
identifiers in \(\mathcal{B}\). The selected candidates precede \(T_q\) in
decoded order: the prompt
\(P_q=[c_{\tau_1};\ldots;c_{\tau_{k_{\mathrm{sel}}}};T_q]\) and the
generated answer \(\hat{y}=\mathcal{M}(P_q)\) are given in
Eq.~\eqref{eq:workflow_prompt}, where semicolons denote prompt
concatenation. The answer may be a single response containing a chain of
thought and a final answer, or a conversation with the agent that leads
to task completion.

\subsection{Workflow}

Figure~\ref{fig:framework} illustrates the architecture and inference
procedure of \model{}. For each query, the system first retrieves a
candidate pool from the memory bank. A trainable Transformer pointer
policy then selects and orders candidate items, which are placed in the
prompt of the LLM agent.

\paragraph{Overall workflow.}
\model{} operates on a memory bank
\(\mathcal{B}=\{b_1,b_2,\ldots,b_N\}\). An entry
can be represented as \(b_i=(T_i,R_i)\), where \(T_i\) contains the task
input and instruction, and \(R_i\) contains the corresponding target
response or reasoning trace. Given a query \(T_q\), the system scores
the bank entries using the frozen embedder \(E\) and approximate
nearest-neighbor search. For example, the retrieval scores
and candidate pool can be written as
\begin{equation}
\begin{aligned}
r_i
&=
\operatorname{sim}\bigl(E(T_q),E(T_i\oplus R_i)\bigr),
\\
\mathcal{C}_q
&=
(c_1,\ldots,c_n)
=
\operatorname{Top}_n
\bigl(\{(b_i,r_i):b_i\in\mathcal{B}\}\bigr).
\end{aligned}
\label{eq:workflow_retrieval}
\end{equation}
Here, $\operatorname{Top}_n$ returns the $n$ entries with the highest
retrieval scores in decreasing order, and \(c_u\) denotes the entry at
pool position \(u\). Conditioned on the query and this candidate pool,
\model{} decodes an ordered sequence of \(k_{\mathrm{sel}}\) candidate positions. These
positions specify both which examples are included in the LLM prompt
and the order in which they are presented.

\paragraph{Model architecture.}
The architecture comprises a frozen embedder $E(\cdot)$ and a
trainable Transformer pointer module \(F_\theta(\cdot)\). The embedder
provides semantic representations of the query and candidate memory
items; the pointer module uses these representations to select items
from the retrieved pool.

The embedder $E(\cdot)$ is instantiated with a pretrained encoder and remains fixed during training. Each candidate $c_u$ is a memory entry $b_i$, written $c_u=(T_u,R_u)$. The embedder encodes the input and concatenated textual content as
\begin{equation}
h_u = E\left(T_u \oplus R_u\right),
\qquad
h_q = E(T_q),
\label{eq:item_embedding}
\end{equation}
where $\oplus$ denotes textual concatenation. Because candidate embeddings can be precomputed when the vector database is built, \model{} encodes the
query online and reuses the representations of the retrieved
candidates.

The pointer module receives the representation sequence
\(\mathbf{H}_q=(h_q,h_1,\ldots,h_n)\). Its encoder contextualizes the
query and candidate representations, producing
\((\tilde h_q,\tilde h_1,\ldots,\tilde h_n)\):
\begin{equation}
(\tilde h_q,\tilde h_1,\ldots,\tilde h_n)
=
\operatorname{Encoder}_{F_\theta}(\mathbf{H}_q).
\label{eq:workflow_contextualization}
\end{equation}
At decoding step $t$, the decoder with weights $W_o$ produces a state $z_t$ and assigns a
logit to each candidate position:
\begin{equation}
\ell_{t,u}=z_t^\top W_o\tilde h_u,
\qquad u=1,\ldots,n.
\label{eq:workflow_pointer_logits}
\end{equation}
To prevent
duplicate selections, positions chosen at earlier steps are masked.
Writing $\bar{\ell}_{t,u}$ for the resulting masked logits, the
decoder policy is
\begin{equation}
p_\theta
\left(
\tau_t
\mid
\mathbf{H}_q,\tau_{<t}
\right)
=
\operatorname{softmax}
\left(
\bar{\ell}_t
\right)_{\tau_t},
\label{eq:memmanager_policy}
\end{equation}
where $\tau_t$ is the next candidate position.
Accordingly, the probability of a decoded sequence of \(k_{\mathrm{sel}}\) positions
factorizes as
\begin{equation}
p_\theta(\tau_{1:k_{\mathrm{sel}}}\mid\mathbf{H}_q)
=
\prod_{t=1}^{k_{\mathrm{sel}}}
p_\theta(\tau_t\mid\mathbf{H}_q,\tau_{<t}).
\label{eq:workflow_sequence}
\end{equation}
Unlike a conventional language-model decoder, the output symbols are
candidate indices rather than natural-language tokens. This makes
memory selection and ordering explicit in the policy.

The selected candidates are concatenated in their decoded order
before the query to form the agent prompt:
\begin{equation}
P_q
=
[c_{\tau_1};\ldots;c_{\tau_{k_{\mathrm{sel}}}};T_q],
\qquad
\hat{y}=\mathcal{M}(P_q).
\label{eq:workflow_prompt}
\end{equation}
Thus, the selected positions determine the in-context examples passed
to the LLM agent and their arrangement in its input. \model{} selects indices from the query-specific candidate pool, not
from the entire memory bank as in Lever-LM~\citep{yang2024lever}.

\subsection{Training approaches}

\paragraph{Preliminaries on RLVR and GRPO.}
Reinforcement learning with verifiable rewards (RLVR) trains a
generation policy using feedback that can be checked directly, for
example by matching a reference answer, running a program, or
validating an output format. In our setting, the trainable policy
selects and orders memory indices, while the frozen LLM agent uses the
selected memories to produce a task output.

For input \(p\), let \(x_p=(T_q,\mathcal{C}_q)\) denote the query and its retrieved
candidate pool, and let \(\mathbf{H}_q\) be the representation sequence
computed from it as in Eq.~\eqref{eq:workflow_contextualization}. The rollout policy \(p_{\theta_{\mathrm{old}}}\)
samples a group of \(G\) selector trajectories
\(\mathcal{T}_p=(\tau_{p,j})_{j=1}^{G}\). Each trajectory specifies an
ordered sequence of candidate positions. Let \(L_{p,j}\) be the number of selected
candidate positions and \(T_{p,j}\) the total number of selector
actions. The frozen agent
produces an output \(\hat y_{p,j}\) conditioned on the selected
memories, and a verifier assigns the scalar reward \(R_{p,j}\).

Group Relative Policy Optimization (GRPO)~\citep{shao2024deepseekmath}
uses a Proximal Policy Optimization (PPO)-style update~\citep{schulman2017proximal} but estimates
advantages without a critic. Given the scalar rewards \(R_{p,j}\), it
computes
\begin{equation}
\begin{aligned}
\bar R_p
  &= \frac{1}{G}\sum_{j=1}^{G} R_{p,j}, \\
s_p^2
  &= \frac{1}{G}\sum_{j=1}^{G}(R_{p,j}-\bar R_p)^2, \\
A_{p,j}
  &= \frac{R_{p,j}-\bar R_p}{s_p+\epsilon_{\mathrm{stab}}}.
\end{aligned}
\label{eq:grpo_advantage}
\end{equation}
Here \(s_p\) is the within-group standard deviation and
\(\epsilon_{\mathrm{stab}} = 1\times10^{-6}\) prevents division by zero. The same sequence advantage
\(A_{p,j}\) is used for every selector action in \(\tau_{p,j}\).

Let \(\tau_{p,j,t}\) be the selector action at step \(t\), and let
\(\xi_{p,j,t}=(x_p,\tau_{p,j,<t})\) denote the corresponding prefix. The
policy ratio and the KL penalty with respect to a frozen reference
selector \(p_{\mathrm{ref}}\) are
\begin{equation}
\begin{aligned}
\rho_{p,j,t}(\theta)
  &=
  \frac{
    p_\theta(\tau_{p,j,t}\mid \xi_{p,j,t})
  }{
    p_{\theta_{\mathrm{old}}}(\tau_{p,j,t}\mid \xi_{p,j,t})
  }, \\
\kappa_\theta(\xi)
  &=
  D_{\mathrm{KL}}\!\bigl(
    p_\theta(\cdot\mid \xi)
    \,\Vert\,
    p_{\mathrm{ref}}(\cdot\mid \xi)
  \bigr).
\end{aligned}
\label{eq:grpo_ratio_kl}
\end{equation}
Writing \(\rho=\rho_{p,j,t}(\theta)\) and letting
\(\operatorname{clip}_\epsilon(\rho)=\operatorname{clip}(\rho,1-\epsilon,1+\epsilon)\),
the action-level surrogate for a fixed sequence advantage \(a\) is
\begin{equation}
\begin{aligned}
\mathcal{L}_{p,j,t}(\theta;a)
  &= \min\{\rho a,\operatorname{clip}_\epsilon(\rho)a\} \\
  &\quad - \beta\,\kappa_\theta(\xi_{p,j,t}),
\end{aligned}
\label{eq:grpo_action_surrogate}
\end{equation}
where \(\epsilon\) is the clipping threshold and \(\beta\) is the
KL coefficient. The objective averages the surrogate over selector
actions in each trajectory and then over trajectories:
\begin{equation}
\begin{aligned}
\bar{\mathcal{L}}_{p,j}(\theta;a)
  &= \frac{1}{T_{p,j}}\sum_{t=1}^{T_{p,j}}
     \mathcal{L}_{p,j,t}(\theta;a), \\
\mathcal{J}_{\mathrm{GRPO}}(\theta)
  &= \mathbb{E}_{p,\mathcal{T}_p}\!
     \left[
       \frac{1}{G}\sum_{j=1}^{G}
       \bar{\mathcal{L}}_{p,j}(\theta;A_{p,j})
     \right].
\end{aligned}
\label{eq:grpo_objective}
\end{equation}
The objective is maximized over \(\theta\), with the sampled selector
trajectories and their advantages held fixed during each policy update.

In multi-reward RLVR, each selector trajectory receives several verifier scores
rather than a single reward. For example, DAPO~\citep{yu2025dapo}
uses answer correctness, format validity, and length compliance as
reward components. If \(y_p\) is the reference answer and
\(\hat y_{p,j}\) is the answer extracted from the frozen agent's
output, the answer-correctness reward is
\begin{equation}
r_{p,j}^{(\mathrm{acc})}
=
\operatorname{Acc}(\hat y_{p,j},y_p),
\label{eq:dapo_acc_reward}
\end{equation}
where \(\operatorname{Acc}(\hat y_{p,j},y_p)\) returns \(1\) if the
answer matches or is equivalent to the reference answer, and \(0\)
otherwise. The format-validity reward is
\begin{equation}
r_{p,j}^{(\mathrm{fmt})}
=
\operatorname{FmtOK}(\hat y_{p,j}),
\label{eq:format_reward}
\end{equation}
where \(\operatorname{FmtOK}(\cdot)\) returns \(1\) if the required
output format is satisfied and \(0\) otherwise. For the length
component, let \(U_{p,j}\) be the number of tokens in the agent output.
Following DAPO, the reward can be written as
\begin{equation}
r_{p,j}^{(\mathrm{len})}
=
\begin{cases}
1, & U_{p,j} \le U_{\text{soft}}, \\[3pt]
\dfrac{U_{\max}-U_{p,j}}{U_{\text{cache}}},
   & U_{\text{soft}} < U_{p,j} \le U_{\max}, \\[5pt]
0, & U_{p,j} > U_{\max},
\end{cases}
\qquad
U_{\text{soft}}=U_{\max}-U_{\text{cache}}.
\label{eq:length_reward}
\end{equation}
These are examples of reward components used in other settings; the
reward set used by our framework is defined separately below.

A common approach combines raw rewards using fixed weights \(w_k\),
\begin{equation}
R_{p,j}
  = \sum_{k\in\mathcal{K}} w_k r_{p,j}^{(k)},
\label{eq:standard_reward_scalarization}
\end{equation}
and then applies Eq.~\eqref{eq:grpo_advantage}. This
\emph{scalarize-then-normalize} order makes the relative influence of
each component depend on its raw reward variation within each group.

GDPO~\citep{liu2026gdpo} instead normalizes each reward component
within the group before combining components. For input \(p\), the
mean and standard deviation of component \(k\) are
\begin{equation}
\begin{aligned}
\bar r_p^{(k)}
  &= \frac{1}{G}\sum_{j=1}^{G}r_{p,j}^{(k)}, \\
\bigl(\sigma_p^{(k)}\bigr)^2
  &= \frac{1}{G}\sum_{j=1}^{G}
     \bigl(r_{p,j}^{(k)}-\bar r_p^{(k)}\bigr)^2 .
\end{aligned}
\label{eq:gdpo_component_stats}
\end{equation}
The corresponding component-wise advantage is
\begin{equation}
A_{p,j}^{(k)}
  =
  \frac{r_{p,j}^{(k)}-\bar r_p^{(k)}}
       {\sigma_p^{(k)}+\epsilon_{\mathrm{stab}}}.
\label{eq:gdpo_component_advantage}
\end{equation}
If a verifier assigns the same reward to every trajectory for an input,
its advantage is zero throughout that group.

With fixed component weights \(\omega_k\), the normalized advantages
are aggregated as
\begin{equation}
\begin{aligned}
\tilde A_{p,j}^{\mathrm{GDPO}}
  &= \sum_{k\in\mathcal{K}}\omega_k A_{p,j}^{(k)}, \\
\omega_k &\geq 0, \qquad
\sum_{k\in\mathcal{K}}\omega_k=1.
\end{aligned}
\label{eq:gdpo_uniform_aggregation}
\end{equation}
Uniform aggregation sets \(\omega_k=1/|\mathcal{K}|\). In the GDPO
formulation considered here, the aggregated advantages may then be
normalized across the rollout batch \(\mathcal{Q}_b\), where
\(M_b=|\mathcal{Q}_b|\). The batch statistics are
\begin{equation}
\begin{aligned}
\mu_{A,b}^{\mathrm{GDPO}}
  &= \frac{1}{M_b}
     \sum_{(p,j)\in\mathcal{Q}_b}\tilde A_{p,j}^{\mathrm{GDPO}}, \\
\bigl(\sigma_{A,b}^{\mathrm{GDPO}}\bigr)^2
  &= \frac{1}{M_b}
     \sum_{(p,j)\in\mathcal{Q}_b}
     \bigl(\tilde A_{p,j}^{\mathrm{GDPO}}-\mu_{A,b}^{\mathrm{GDPO}}\bigr)^2 .
\end{aligned}
\label{eq:gdpo_batch_stats}
\end{equation}
The resulting sequence advantage is
\begin{equation}
\hat A_{p,j}^{\mathrm{GDPO}}
  =
  \frac{\tilde A_{p,j}^{\mathrm{GDPO}}-\mu_{A,b}^{\mathrm{GDPO}}}
       {\sigma_{A,b}^{\mathrm{GDPO}}+\epsilon_{\mathrm{stab}}}.
\label{eq:gdpo_batch_normalization}
\end{equation}
It replaces \(A_{p,j}\) in Eq.~\eqref{eq:grpo_objective}. The
action-level surrogate is unchanged, and all selector actions in a
trajectory receive the same sequence advantage.

\paragraph{Reward design.}
Our framework trains a memory selector to improve the downstream
performance of a frozen LLM agent, rather than directly optimizing the
LLM backbone. Accordingly, its reward components differ from the DAPO
examples above. The reward set used in our framework is
\[
\mathcal{K}
=
\{\mathrm{suc},\mathrm{div},\mathrm{sv}\},
\]
comprising task success, memory diversity, and self-verification.

The first component is the success reward:
\begin{equation}
r_{p,j}^{(\mathrm{suc})}
=
\operatorname{Succ}(\hat y_{p,j},y_p)
\in\{0,1\},
\label{eq:suc_reward}
\end{equation}
where \(\hat y_{p,j}\) is the output produced by the frozen agent
conditioned on the memories selected by trajectory \(\tau_{p,j}\).
The verifier \(\operatorname{Succ}(\cdot,y_p)\) returns \(1\) if the
task-defined outcome is successful and \(0\) otherwise. For navigation
tasks, success can indicate that a specified item or room has been
found; for tool-calling tasks, it can indicate that the required tool
call succeeds; and for mathematical reasoning tasks, it can use the
answer-correctness criterion in Eq.~\eqref{eq:dapo_acc_reward}. Thus,
the success reward evaluates the downstream task outcome, not the
selector's index sequence in isolation.

The second component is a diversity reward inspired by the
conditional determinantal point process (DPP) objective in
CEIL~\citep{ye2023compositional}. In our setting, the candidate pool
has already been retrieved for the current query, and task utility is
assessed separately by the success reward. We therefore use a
DPP-inspired log-determinant term to discourage redundant memory
selections.

For input \(p\) and rollout \(j\), let
\[
\mathcal{S}_{p,j}
=
\{c_{\tau_{p,j,t}}:t=1,\ldots,L_{p,j}\}
\]
be the set of selected memories, where \(L_{p,j}\) is the actual
number of selected candidate positions. Let \(\bar h_{p,j,t}\) be the
unit-normalized frozen-embedder representation of the \(t\)-th
selected memory. The Gram kernel is
\begin{equation}
\mathbf{K}_{p,j}^{\mathrm{div}}[a,b]
=
\bar h_{p,j,a}^{\top}\bar h_{p,j,b},
\qquad
a,b\in\{1,\ldots,L_{p,j}\}.
\label{eq:diversity_kernel}
\end{equation}
For \(L_{p,j}\geq 1\), define the diversity reward as
\begin{equation}
r_{p,j}^{(\mathrm{div})}
=
\frac{
  \log\det\!\left(
    \mathbf I_{L_{p,j}}
    +\mathbf K_{p,j}^{\mathrm{div}}/\epsilon_{\mathrm{div}}
  \right)
}{
  L_{p,j}\log\!\left(1+1/\epsilon_{\mathrm{div}}\right)
},
\qquad
\epsilon_{\mathrm{div}}>0.
\label{eq:diversity_reward}
\end{equation}
If no memory is selected, we define
\(r_{p,j}^{(\mathrm{div})}=0\).

Because the representations are unit-normalized,
\(\mathbf K_{p,j}^{\mathrm{div}}\) is positive semidefinite and has
unit diagonal. Let its eigenvalues be
\(\lambda_1,\ldots,\lambda_{L_{p,j}}\). Then
\(\lambda_a\geq 0\) and
\(\sum_a\lambda_a=L_{p,j}\), so
\[
0
\leq
\log\det\!\left(
  \mathbf I_{L_{p,j}}
  +\mathbf K_{p,j}^{\mathrm{div}}/\epsilon_{\mathrm{div}}
\right)
=
\sum_a\log(1+\lambda_a/\epsilon_{\mathrm{div}})
\leq
L_{p,j}\log(1+1/\epsilon_{\mathrm{div}}),
\]
where the upper bound follows from the concavity of
\(\log(1+x)\). Consequently,
\(r_{p,j}^{(\mathrm{div})}\in[0,1]\). A larger value indicates a
more diverse selected set: semantically similar memories contribute
more redundant kernel vectors and tend to yield a smaller
log-determinant. This reward is permutation-invariant, so it evaluates
the selected set rather than its ordering; the selector can still
learn ordering from downstream task feedback.

The third component is a self-verification reward. For each input
\(x_p\), the rollout policy samples \(G\) selector trajectories
\(\tau_{p,1},\ldots,\tau_{p,G}\). Let \(T_{p,j}\) be the number of
selector actions in trajectory \(\tau_{p,j}\). We measure the rollout
policy's average log-likelihood for the selector trajectory as
\begin{equation}
\phi_{p,j}
=
\frac{1}{T_{p,j}}
\sum_{t=1}^{T_{p,j}}
\log p_{\theta_{\mathrm{old}}}
\left(
\tau_{p,j,t}
\mid
x_p,\tau_{p,j,<t}
\right).
\label{eq:self_verification_likelihood}
\end{equation}
Averaging over selector actions reduces the direct effect of
trajectory length on this score. The score measures the policy's
relative generation preference for a selector trajectory; it is not a
calibrated probability that the downstream task is successful.

We compare each trajectory with the other trajectories for the same input
and define its relative likelihood score as
\begin{equation}
v_{p,j}
=
\frac{1}{G}
\sum_{j'=1}^{G}
\sigma\!\left(
\frac{\phi_{p,j}-\phi_{p,j'}}{\eta_{\mathrm{sv}}}
\right),
\qquad
\eta_{\mathrm{sv}}>0,
\label{eq:self_verification_relative_score}
\end{equation}
where \(\sigma(\cdot)\) is the sigmoid function and
\(\eta_{\mathrm{sv}}\) controls the smoothness of the pairwise
comparisons. A larger \(v_{p,j}\) indicates that the policy assigns a
higher average likelihood to \(\tau_{p,j}\) relative to the other
trajectories in the group.

Likelihood alone should not determine the direction of the learning
signal: doing so could favor a likely but unsuccessful trajectory.
We therefore use the success reward already defined in
Eq.~\eqref{eq:suc_reward} as the success label and define
\begin{equation}
r_{p,j}^{(\mathrm{sv})}
=
r_{p,j}^{(\mathrm{suc})}\bigl(1-v_{p,j}\bigr).
\label{eq:self_verification_reward}
\end{equation}
Thus, the self-verification reward is positive only for successful
trajectories, and assigns a larger value to successful trajectories
that are less favored by the policy relative to their group. Since
\(r_{p,j}^{(\mathrm{suc})}\in\{0,1\}\) and \(v_{p,j}\in[0,1]\),
\(r_{p,j}^{(\mathrm{sv})}\in[0,1]\). Task success determines the
direction of this signal, while relative likelihood provides an
additional basis for distinguishing successful rollouts. The
likelihood scores and self-verification rewards are computed from the
rollout group and treated as fixed reward values during the subsequent
policy update.

The self-verification signal is included as the independent reward
component \(r_{p,j}^{(\mathrm{sv})}\), alongside task success and
diversity; it is not folded into the success reward. Accordingly,
it is normalized and aggregated separately in the multi-reward update.

\paragraph{SV-GRPO: multi-reward policy optimization.}
The preceding paragraph defines the self-verification signal. In
practice, policy optimization may need to account for multiple reward
components at the same time. This section specifies how SV-GRPO
computes component-wise advantages and combines them. The method
retains within-group relative information for each component and
adjusts their aggregation weights according to smoothed reward
variation, while preserving the total weight assigned to the
components.

Different reward components can have different learning dynamics.
For example, structural constraints may be learned earlier than task
accuracy. Even when an auxiliary objective is close to saturation,
residual variation in its reward may still affect a group-relative
update. SV-GRPO therefore uses an empirical difficulty proxy based on
within-group reward variation and adjusts the component weights
accordingly. This proxy characterizes variation in the current
rollouts; it does not directly estimate the true task difficulty or
failure probability.

Consider training step \(r\), with \(N_{\mathrm{in}}\) inputs and \(G\) sampled
selector trajectories per input. Let
\(r_{p,j}^{(k)}\in[0,1]\) denote component \(k\)'s reward for
trajectory \(j\) of input \(p\), with larger values indicating better
satisfaction of the corresponding objective. All three rewards defined
above lie in this range. SV-GRPO first computes a separate
within-group advantage for each reward component:
\begin{equation}
\begin{aligned}
\bar r_p^{(k)}
&=
\frac{1}{G}\sum_{j=1}^{G}r_{p,j}^{(k)},
\\
\sigma_p^{(k)}
&=
\sqrt{
  \frac{1}{G}\sum_{j=1}^{G}
  \left(r_{p,j}^{(k)}-\bar r_p^{(k)}\right)^2
},
\\
A_{p,j}^{(k)}
&=
\frac{
  r_{p,j}^{(k)}-\bar r_p^{(k)}
}{
  \sigma_p^{(k)}+\epsilon_{\mathrm{stab}}
}.
\end{aligned}
\label{eq:sv_grpo_component_advantage}
\end{equation}
Here, \(\epsilon_{\mathrm{stab}}>0\) prevents division by zero. This normalization
removes differences in scale between components before they are
aggregated.

To construct the difficulty proxy, SV-GRPO averages each component's
within-group standard deviation across the \(N_{\mathrm{in}}\) inputs:
\begin{equation}
\begin{aligned}
\bar\sigma_k^{(r)}
&=
\frac{1}{N_{\mathrm{in}}}\sum_{p=1}^{N_{\mathrm{in}}}\sigma_p^{(k)}, \\
d_k^{(r)}
&=
1-\frac{1}{1+\bar\sigma_k^{(r)}}.
\end{aligned}
\label{eq:sv_grpo_batch_difficulty}
\end{equation}
Thus, the proxy is based on within-input rollout variation rather
than on variation between different inputs. It increases with the
average within-group standard deviation: \(d_k^{(r)}\) is close to
zero when the component has little within-group variation and is
larger when the component more strongly distinguishes rollouts. For
rewards in \([0,1]\), each within-group standard deviation is at most
\(1/2\), so \(d_k^{(r)}\in[0,1/3]\).

Reward variation is not equivalent to the degree to which an
objective is satisfied. A consistently satisfied objective and a
consistently unsatisfied objective can both have low within-group
variation. Accordingly, \(d_k^{(r)}\) should be interpreted as an
empirical variation-based proxy, not as a direct measure of task
difficulty or failure rate.

To reduce noise across batches, SV-GRPO maintains an exponential
moving average (EMA) of the proxy:
\begin{equation}
\eta_k^{(r)}
=
(1-m)\eta_k^{(r-1)}
+
m d_k^{(r)},
\qquad
m\in(0,1].
\label{eq:sv_grpo_difficulty_ema}
\end{equation}
Here, \(m\) is the moving-average update rate. In practice,
\(\eta_k^{(0)}\) can be initialized using the first batch's proxy or by
assigning the same initial value to every reward component.

Given baseline weights \(w_k^0\) (the weights \(w_k\) in
Eq.~\eqref{eq:standard_reward_scalarization}), the unnormalized adaptive weights are
\begin{equation}
\tilde w_k^{(r)}
=
w_k^0
\left(\eta_k^{(r)}+\epsilon_d\right)^\gamma,
\qquad
\epsilon_d>0,
\quad
\gamma\geq 0.
\label{eq:sv_grpo_effective_weight}
\end{equation}
The baseline weights satisfy \(w_k^0\geq 0\), with at least one
strictly positive weight. The positive constant \(\epsilon_d\)
prevents a component with positive baseline weight from receiving
zero unnormalized weight solely because its smoothed proxy is zero.
The parameter \(\gamma\) controls the strength of adaptation: smaller
values keep the adaptive weights closer to the baseline weighting,
whereas larger values place relatively more weight on components with
larger smoothed proxies.

SV-GRPO normalizes the adaptive weights to preserve their baseline
total:
\begin{equation}
\hat w_k^{(r)}
=
\tilde w_k^{(r)}
\frac{
  \sum_{k\in\mathcal{K}}w_k^0
}{
  \sum_{k\in\mathcal{K}}\tilde w_k^{(r)}
}.
\label{eq:sv_grpo_normalized_weight}
\end{equation}
Consequently,
\begin{equation}
\sum_{k\in\mathcal{K}}\hat w_k^{(r)}
=
\sum_{k\in\mathcal{K}}w_k^0.
\end{equation}
This normalization changes the relative component weights without
changing their total. It does not, however, guarantee that the
variance of the aggregated advantage remains constant, since that
variance also depends on correlations between component advantages.

Finally, SV-GRPO aggregates the normalized component advantages using
the adaptive weights:
\begin{equation}
A_{p,j}^{\mathrm{SV\text{-}GRPO}}
=
\sum_{k\in\mathcal{K}}
\hat w_k^{(r)}A_{p,j}^{(k)}.
\label{eq:sv_grpo_multi_reward_advantage}
\end{equation}
Substituting \(A_{p,j}^{\mathrm{SV\text{-}GRPO}}\) for \(A_{p,j}\) in
Eq.~\eqref{eq:grpo_objective} gives the SV-GRPO policy objective for
multiple rewards. When the reward set includes the self-verification
component, the signal defined in Eq.~\eqref{eq:self_verification_reward}
participates in the update through its own within-group advantage.

When \(\gamma=0\), every adaptive factor equals one, and the normalized
weights reduce to their baseline values:
\begin{equation}
\hat w_k^{(r)}=w_k^0,
\qquad
A_{p,j}^{\mathrm{SV\text{-}GRPO}}
=
\sum_{k\in\mathcal{K}}w_k^0 A_{p,j}^{(k)}.
\end{equation}
Thus, SV-GRPO reduces to fixed-weight aggregation of
component-wise normalized advantages. If \(w_k^0=1/|\mathcal{K}|\) for all
components, this aggregation matches GDPO's uniform
component-aggregation step in Eq.~\eqref{eq:gdpo_uniform_aggregation}.
It does not include GDPO's additional batch-level normalization in
Eq.~\eqref{eq:gdpo_batch_normalization}; the two complete optimization
procedures should therefore not be treated as identical.

When \(\gamma>0\), components with lower smoothed within-group
variation receive relatively less weight, while components with higher
variation receive relatively more weight. If a structural reward has
low within-group variation while task success still varies across
rollouts, the adaptive weighting can reduce the former's relative
influence and increase the latter's, while retaining positive weight
for components with positive baseline weights.

\section{Experiments}

\subsection{Datasets}

\paragraph{ALFWorld.}
ALFWorld~\citep{shridhar2020alfworld} is an interactive household-task
benchmark that maps ALFRED tasks to text-based TextWorld environments.
It covers six task types: Pick \& Place, Examine in Light, Clean \&
Place, Heat \& Place, Cool \& Place, and Pick Two \& Place. We use
text-only observations and actions, without visual input. The benchmark
contains 3,827 instances: 3,553 for training, 274 for
\texttt{valid\_seen} and \texttt{valid\_unseen}.

\paragraph{BREAK.}
BREAK~\citep{wolfson2020break} contains human-annotated Question
Decomposition Meaning Representations (QDMRs): ordered natural-language
steps that decompose a question, with later steps referring to earlier
results. Its 83,978 examples span ten question-answering benchmarks and
comprise 60,150 standard and 23,828 high-level QDMRs. The standard
split has 44,321 training, 7,760 development, and 8,069 test examples;
the high-level split has 17,503, 3,130, and 3,195, respectively. For
our text-only task, the model receives the question text and generates
a decomposition, without images, database contents, or a requirement
to answer the question. The text-origin subsets contain 18,738 standard
examples from ComQA, ComplexWebQuestions, and DROP, and 23,828
high-level examples from ComplexWebQuestions, DROP, and HotpotQA-hard. In this work, we experiment on the standard split.

\paragraph{ZebraLogic.}
ZebraLogic~\citep{lin2025zebralogic} contains 1,000 programmatically
generated logic-grid puzzles across 25 configurations
(\(N,M\in\{2,\ldots,6\}\)), with 40 puzzles per configuration. SAT-based
verification ensures a unique solution. Each puzzle averages 10.4
clues (median: 9), from which the model infers the attributes assigned
to each house.

\paragraph{AIME-24/AIME-25.}
AIME-24\footnote{\url{https://huggingface.co/datasets/HuggingFaceH4/aime_2024}} and AIME-25\footnote{\url{https://huggingface.co/datasets/MathArena/aime_2025}} each contain 30
problems: 15 from AIME I and 15 from AIME II. Answers are integers
between 0 and 999.

\paragraph{MMLU-Pro.}
MMLU-Pro~\citep{wang2024mmlu} evaluates knowledge and reasoning across
14 disciplines, with 12,032 test questions and 70 validation examples
(five per category). Its Math subset contains 1,351 questions: 846 from
MMLU, 344 from TheoremQA, and 161 from SciBench. Questions are
multiple-choice, usually with up to ten options, and include answer
labels and category and source metadata.

\paragraph{LiveCodeBench v5.}
LiveCodeBench v5~\citep{jain2025livecodebench} evaluates code generation,
self-repair, execution, and test-output prediction using problems
primarily from LeetCode, AtCoder, and Codeforces. A commonly used public
snapshot contains approximately 1,052 problems; the exact count varies
by release and filtering. The benchmark has no conventional fixed
train/validation/test split: subsets are organized by task, platform,
or difficulty and may overlap. Reproducible subgroup statistics
therefore require reporting the snapshot or repository version.

\paragraph{Metrics.}
We use task-specific metrics. For ALFWorld, success rate (SR) is the
proportion of episodes completed successfully. For BREAK, we report SARI, which compares
added, kept, and deleted n-grams against the input and references. For
the reasoning and knowledge benchmarks (ZebraLogic, AIME-24, AIME-25, and
MMLU-Pro), we report \(\mathrm{avg@}64\), the percentage of 64 sampled
agent responses that yield the correct answer (the exact solution grid
for ZebraLogic and the correct option for MMLU-Pro). For LiveCodeBench
v5, pass@1 counts a problem as solved only when the generated program
passes all available tests.

\subsection{Baselines}

Unless otherwise stated, memory-selection baselines use the same memory banks and frozen LLM backbone as \model{}. They differ in how examples are selected, ordered, or presented.

\smallskip
\noindent\textbf{Input--Output prompting.}
The model receives the task instruction and produces a final answer without an explicit request for intermediate reasoning.

\smallskip
\noindent\textbf{Chain-of-Thought prompting.}
Following \citet{Wei2022ChainOT}, the model is prompted to reason step by step before giving its answer.

\smallskip
\noindent\textbf{ComplexCoT.}
ComplexCoT~\citep{fu2022complexity} encourages more elaborate, structured reasoning, particularly for tasks requiring multi-stage inference.

\smallskip
\noindent\textbf{Sparse-Retrieval.}
This baseline ranks memory entries by lexical relevance using BM25~\citep{chen2017reading,robertson2009probabilistic} and places the highest-ranked examples in the prompt.

\smallskip
\noindent\textbf{Dense-Retrieval.}
Following dense passage retrieval~\citep{karpukhin2020dense}, this baseline uses a frozen embedder to rank examples by semantic similarity. Dense retrieval is also common in in-context learning~\citep{li2024configure}.

\smallskip
\noindent\textbf{Reranker.}
A pretrained document-ranking model, BGE-reranker-v2-m3, reorders memory items by relevance.\footnote{\url{https://huggingface.co/BAAI/bge-reranker-v2-m3}}

\smallskip
\noindent\textbf{Memento.}
Memento~\citep{zhou2025memento} learns a utility-aware policy to select cases from an episodic memory bank while keeping the backbone LLM frozen. It updates its selection policy using task rewards.

\smallskip
\noindent\textbf{UDR.}
UDR~\citep{Li2023UnifiedDR} uses task-conditioned bi-encoder representations to rank demonstrations. It learns from frozen-LLM feedback on candidate utility, using ranking and contrastive objectives, with iterative mining to refresh hard candidates.

\smallskip
\noindent\textbf{Lever-LM.}
Lever-LM~\citep{yang2024lever} autoregressively generates demonstration indices, representing both example selection and order. It is trained to reproduce offline sequences chosen with the help of a frozen LLM scorer.

\smallskip
\noindent\textbf{CEIL.}
CEIL (Compositional Exemplars for In-context Learning)~\citep{ye2023compositional} selects demonstrations jointly, balancing relevance to the query with diversity among examples. It trains a set-level retriever using frozen-LLM feedback and selects examples through maximum a posteriori inference.

\subsection{Experimental settings}

\paragraph{Memory banks and dataset splits.}
For ALFWorld, we divide the training set into three subsets in the
ratio \(2:7.5:0.5\), corresponding to \(20\%\), \(75\%\), and \(5\%\),
respectively. The first subset is used to construct the memory bank,
while the second and third subsets are used for selector training and
validation, respectively. Before splitting the data, we remove any
training instances that are identical to examples in
\texttt{valid\_seen} or \texttt{valid\_unseen}. We combine these two
subsets and use the resulting set as the final test set.

For BREAK, we apply the same three-way split, using the training set
from the standard split. The test set from the standard split is used
for final evaluation.

For the mathematical benchmarks, we construct the memory bank
\(\mathcal{B}\) from Mixture-of-Thoughts,\footnote{\url{https://huggingface.co/datasets/open-r1/Mixture-of-Thoughts}}
using \(5{,}000\) mathematics examples. Each case \(b=(T,R)\) consists
of a problem \(T\) and a recorded response \(R\), including a
DeepSeek-R1 reasoning trace and the final answer. We draw a separate
set of \(5{,}000\) examples from the same collection for selector
training, with \(5\%\) of these \(5{,}000\) examples (250 examples) held out for validation. These examples are not
included in the memory bank. We use the benchmark test sets directly
for final evaluation.

For LiveCodeBench v5, we construct the memory bank \(\mathcal{B}\) from
OpenCodeReasoning\footnote{\url{https://huggingface.co/datasets/nvidia/OpenCodeReasoning}}
by randomly sampling \(5{,}000\) unique Python problems. Each case
\(b=(T,R)\) consists of a problem \(T\) and a recorded response \(R\),
including a reasoning trace and the final answer. We draw a separate
set of \(5{,}000\) examples from the same collection for selector
training, with \(5\%\) of these \(5{,}000\) examples (250 examples) held out for validation; these examples are not
included in the memory bank. We use the benchmark test set directly
for final evaluation.

\paragraph{Compute environment.}
All experiments are run on a single server equipped with NVIDIA A800 GPUs with 80 GB HBM. Seven GPUs are used to deploy the LLM agent, while the remaining one is used for selector training and evaluation.

\paragraph{LLM backbones.}
We evaluate \model{} with agents whose LLM backbones are: (a) Qwen3-32B-Instruct~\citep{yang2025qwen3}; (b) Phi-4-reasoning (14B)~\citep{abdin2025phi}; (c) Mistral-Nemo (12B)\footnote{\url{https://huggingface.co/nvidia/Mistral-NeMo-12B-Instruct}}. The LLM agents generate responses with temperature 1.0 and top-p sampling with \(p=0.95\). For ALFWorld, a single response is capped at 200 tokens, and the number of conversation rounds is capped at 30. For all other tasks, the response is capped at 10,000 tokens.

\paragraph{Training setups.} The frozen embedder $E(\cdot)$ is initialized with BGE-base-en~\citep{xiao2024c}. On top of the frozen representations, we train a Transformer pointer module $F_\theta$ with 1-layer Transformer encoder (8 attention heads, GELU activation) and a pointer module that decodes memory items. The hidden size of $F_\theta$ is set to match the output dimensionality of the corresponding embedder.

Our implementation is built on the \textsc{Open-R1}\footnote{\url{https://github.com/huggingface/open-r1}} framework, which provides the main codebase and reinforcement-learning infrastructure. \textsc{Open-R1} integrates several commonly used libraries, including Hugging Face \textsc{Transformers}\footnote{\url{https://github.com/huggingface/transformers}}, \textsc{vLLM}\footnote{\url{https://github.com/vllm-project/vllm}}, and \textsc{TRL}\footnote{\url{https://github.com/huggingface/trl}}. This implementation stack enables efficient batched inference, stable policy optimization, and scalable training for reinforcement learning with verifiable rewards.

For training the selector, we use the reward-component set \(\mathcal{K}=\{\mathrm{suc},\mathrm{div},\mathrm{sv}\}\), corresponding to the success reward, the diversity reward and the self-verification reward. Unless otherwise specified, the initial weights are uniform, with \(w_k^0=1.0\) for all \(k\in\mathcal{K}\). For the diversity reward, $\epsilon_{\mathrm{div}}$ is set to 0.1. For the self-verification reward, $\eta_{\mathrm{sv}}$ is set to 1.5. For dynamic weighting, we set the EMA initial values according to the first batch, EMA update rate to \(m=0.2\), the strength parameter to \(\gamma=1.5\), the stabilizers to \(\epsilon_d=1.0\) and \(\epsilon_{\mathrm{stab}}=1\times10^{-6}\). We set these hyper-parameters a priori, due to limited training resources. We apply the AdamW optimizer. The learning rate is set to $1\times 10^{-4}$, and the KL regularization coefficient is set to $0.04$. For each query, we sample $G=8$ candidate index sequences using temperature $1.0$ and top-p sampling with $p=0.95$. The batch size is 32. For the clipped policy objective, we use asymmetric clipping with $\epsilon_{\mathrm{upper}}=0.28$ and $\epsilon_{\mathrm{lower}}=0.20$, corresponding to the interval $[1-\epsilon_{\mathrm{lower}},1+\epsilon_{\mathrm{upper}}]$. Training is performed for $2{,}000$ update steps. Following DAPO~\citep{yu2025dapo}, we discard non-informative groups in which all sampled sequences receive identical success rewards, and retain groups that contain reward discrepancies across rollouts. We save checkpoints every $200$ steps, evaluate them on the validation set, and use the checkpoint with the highest average success reward on the validation set.

\paragraph{Inference setups.} For each query, we first apply \textsc{Dense-Retrieval} to retrieve a candidate pool of $n=64$ memory entries from the task-specific bank. Conditioned on the query and these retrieved candidates, our selector autoregressively produces an ordered sequence of $k_{\mathrm{sel}}=4$ memory items for prompting the frozen backbone model. For decoding the item sequence, we employ the greedy decoding strategy.

\subsection{Main results}

\paragraph{Results with Qwen3-32B-Instruct.}
Table~\ref{tab:main_results} compares AdaMem with prompting-based,
retrieval-based, and learned memory-selection methods across seven
benchmarks. AdaMem achieves the highest reported score in every
column. On ALFWorld, it reaches an SR of \(54.6\%\), exceeding the
strongest competing result, \(53.2\%\) from Memento, by
\(1.4\) percentage points. On BREAK, AdaMem obtains an SARI score of
\(87.6\%\), a \(3.4\)-percentage-point gain over Memento (\(84.2\%\)). For
ZebraLogic, its \(\mathrm{avg@}64\) score is \(93.5\%\), compared with
\(90.6\%\) for both Sparse-Retrieval and CEIL.

The advantage is also consistent across the mathematical reasoning,
knowledge, and code benchmarks. AdaMem scores \(89.9\%\) on AIME-24,
\(78.8\%\) on AIME-25, and \(83.7\%\) on MMLU-Pro, improving on the
strongest alternative in each column by \(2.5\), \(3.8\), and
\(3.9\) percentage points, respectively. On LiveCodeBench v5, it
achieves \(68.7\%\) pass@1, \(3.9\) points above the \(64.8\%\)
reported for Lever-LM. Taken together, these results show that
AdaMem performs strongly across tasks with different output
requirements, rather than improving only on one benchmark or metric.

\begin{table}[!htbp]
\centering
\setlength{\tabcolsep}{2.5pt}
\renewcommand{\arraystretch}{1.17}
\resizebox{1.00\linewidth}{!}{%
\begin{tabular}{@{}lccccccc@{}}
\toprule
\multirow{2}*{\textbf{Method}} & ALFWorld & BREAK & ZebraLogic & AIME-24 & AIME-25 & MMLU-Pro & LiveCodeBench v5 \\
 & SR & SARI & \(\mathrm{avg@}64\) & \(\mathrm{avg@}64\) & \(\mathrm{avg@}64\) & \(\mathrm{avg@}64\) & \(\mathrm{pass@}1\) \\
\midrule
IO & 51.3 & 79.6 & 27.4 & 26.9 & 18.3 & 47.7 & 54.9 \\
CoT & 50.6 & 80.1 & 83.9 & 80.1 & 71.8 & 76.6 & 62.3 \\
ComplexCoT & 51.1 & 75.1 & 80.3 & 80.9 & 71.6 & 75.1 & 62.8 \\
Sparse-Retrieval & 51.7 & 82.2 & 90.6 & 86.3 & 73.7 & 78.9 & 63.5 \\
Dense-Retrieval & 52.3 & 83.4 & 87.0 & 86.7 & 73.9 & 78.8 & 64.1 \\
Reranker & 52.1 & 81.3 & 84.4 & 87.1 & 72.7 & 77.9 & 63.3 \\
Memento & 53.2 & 84.2 & 90.1 & 87.4 & 75.0 & 79.8 & 64.1 \\
UDR & 52.5 & 77.2 & 83.9 & 86.4 & 74.5 & 77.2 & 64.6 \\
Lever-LM & 52.9 & 81.3 & 88.0 & 86.7 & 74.9 & 78.8 & 64.8 \\
CEIL & 52.6 & 83.0 & 90.6 & 87.1 & 74.5 & 79.4 & 63.6 \\
AdaMem & \textbf{54.6} & \textbf{87.6} & \textbf{93.5} & \textbf{89.9} & \textbf{78.8} & \textbf{83.7} & \textbf{68.7} \\
\bottomrule
\end{tabular}%
}
\caption{Performance (\%) of the evaluated methods across seven benchmarks using the Qwen3-32B-Instruct backbone. IO: Input--Output prompting; CoT: Chain-of-Thought prompting. Boldface indicates the highest score in each column.}
\label{tab:main_results}

\end{table}

\paragraph{Results with additional LLM backbones.}
Table~\ref{tab:main_results_2} reports results for Phi-4-reasoning
(14B) and Mistral-Nemo (12B) on AIME-25, MMLU-Pro, and LiveCodeBench
v5. AdaMem again obtains the highest score in all six comparisons.
With Phi-4-reasoning, it scores \(66.6\%\), \(74.6\%\), and
\(56.2\%\) on the three benchmarks, respectively. These results
exceed the corresponding Lever-LM scores by \(3.5\), \(2.9\), and
\(2.6\) percentage points. With Mistral-Nemo, AdaMem achieves
\(46.1\%\) on AIME-25, \(54.7\%\) on MMLU-Pro, and \(49.2\%\) on
LiveCodeBench v5, improving on Lever-LM by \(4.6\), \(3.8\), and
\(3.8\) points, respectively.

Across the backbones and benchmarks reported here, AdaMem consistently
outperforms the strongest listed comparison method. These results
indicate that its performance advantage is not limited to the
Qwen3-32B-Instruct setting.

\begin{table}[!htbp]
\centering
\setlength{\tabcolsep}{7.3pt}
\renewcommand{\arraystretch}{1.17}
\resizebox{0.95\linewidth}{!}{%
\begin{tabular}{@{}llccc@{}}
\toprule
\multirow{2}{*}{LLM backbone } & \multirow{2}{*}{Method} & AIME-25 & MMLU-Pro & LiveCodeBench v5 \\
& & \(\mathrm{avg@}64\) & \(\mathrm{avg@}64\) & \(\mathrm{pass@}1\) \\
\midrule
\multirow{4}{*}{Phi-4-reasoning (14B)} & CoT & 61.3 & 71.2 & 51.8 \\
& Dense-Retrieval & 61.9 & 71.4 & 53.1 \\
& Lever-LM & 63.1 & 71.7 & 53.6 \\
 & AdaMem & \textbf{66.6} & \textbf{74.6} & \textbf{56.2} \\
 \midrule
\multirow{4}{*}{Mistral-Nemo (12B)} & CoT & 38.6 & 44.2 & 39.4 \\
& Dense-Retrieval & 39.8 & 48.5 & 44.7 \\
& Lever-LM & 41.5 & 50.9 & 45.4 \\
 & AdaMem & \textbf{46.1} & \textbf{54.7} & \textbf{49.2} \\

\bottomrule
\end{tabular}%
}
\caption{Performance (\%) on AIME-25, MMLU-Pro, and LiveCodeBench v5 using Phi-4-reasoning and Mistral-Nemo. CoT: Chain-of-Thought prompting. Boldface indicates the highest score for each benchmark and backbone.}
\label{tab:main_results_2}
\end{table}

\FloatBarrier
\subsection{Ablation studies and further analysis}

\paragraph{Core component ablation.}
Table~\ref{tab:component_ablation} examines the choice of memory bank
and the contribution of the main components in \model{}. We compare
three bank configurations: a case-based bank, in which each entry
pairs a task query with its solution trajectory; an experience-based
bank, which contains experiences distilled from historical cases
following TF-GRPO~\citep{cai2025training}; and a mixed bank that combines
case-based and experience-based entries.

The three bank configurations yield similar results for \model{}.
Using the case-based bank gives the highest scores on AIME-25
(\(\mathrm{avg@}64=78.8\%\)) and MMLU-Pro
(\(\mathrm{avg@}64=83.7\%\)), while the mixed bank gives the highest
score on LiveCodeBench v5 (\(\mathrm{pass@}1=68.9\%\)). Across all
three benchmarks, the scores for \model{} vary by no more than
\(0.3\) percentage points across bank types. Each configuration also
outperforms Dense-Retrieval and Lever-LM with the corresponding bank.
These results suggest that \model{} performs consistently across the
tested memory-bank constructions, with no single bank type leading on
every benchmark.

The second group of ablations evaluates candidate retrieval, sequential
decoding, memory ordering, and the encoder layer. Relative to
Dense-Retrieval, the full \model{} configuration improves the scores by
\(4.9\), \(4.9\), and \(4.6\) percentage points on AIME-25, MMLU-Pro,
and LiveCodeBench v5, respectively. Removing candidate retrieval---and
thus selecting directly from the entire bank---reduces these scores by
\(3.2\), \(3.8\), and \(3.5\) points, respectively, while also making
selection more memory-intensive. Selecting the final items without
sequential decoding leads to decreases of \(2.3\), \(2.1\), and \(1.9\)
points. Shuffling the selected items also reduces performance, by
\(0.7\), \(1.0\), and \(1.3\) points, indicating that the order in
which memories are presented matters in addition to their membership
in the selected set. The remaining ablation, removing the encoder
layer, reduces the scores by \(1.5\), \(1.8\), and \(1.8\) points.
Together, these comparisons support the use of retrieval, sequential
decoding, an explicit stopping action, and encoder-based
contextualization in the full selector. The table reports averages
over five runs; since it does not include dispersion estimates, the
differences should be interpreted descriptively.

\begin{table}[!htbp]
\centering
\setlength{\tabcolsep}{10.0pt}
\renewcommand{\arraystretch}{1.17}
\resizebox{0.94\linewidth}{!}{%
\begin{tabular}{lccc}
\toprule
\multirow{2}*{\textbf{Method }} & AIME-25 & MMLU-Pro & LiveCodeBench v5 \\
& \(\mathrm{avg@}64\) & \(\mathrm{avg@}64\) & \(\mathrm{pass@}1\) \\
\midrule
\multicolumn{4}{c}{\textbf{\emph{Group 1: type of memory bank }}} \\
\midrule
Dense-Retrieval + case bank & 73.9 & 78.8 & 64.1 \\
Lever-LM + case bank & 74.9 & 78.8 & 64.8 \\
\rowcolor{gray!15}
AdaMem + case bank & \textbf{78.8} & \textbf{83.7} & 68.7 \\
Dense-Retrieval + experience bank & 72.8 & 78.2 & 63.6 \\
Lever-LM + experience bank & 74.5 & 78.6 & 64.4 \\
AdaMem + experience bank & 78.6 & 83.5 & 68.6 \\
Dense-Retrieval + mixed bank & 74.0 & 78.4 & 63.9 \\
Lever-LM + mixed bank & 74.8 & 78.9 & 64.7 \\
AdaMem + mixed bank & 78.7 & 83.6 & \textbf{68.9} \\
\midrule
\multicolumn{4}{c}{\textbf{\emph{Group 2: architecture \& workflow design }}} \\
\midrule
Dense-Retrieval & 73.9 & 78.8 & 64.1 \\
\rowcolor{gray!15}
AdaMem (full) & \textbf{78.8} & \textbf{83.7} & \textbf{68.7} \\
w/o candidate retrieval & 75.6 & 79.9 & 65.2 \\
w/o sequential decoding & 76.5 & 81.6 & 66.8 \\
w/ shuffled order & 78.1 & 82.7 & 67.4 \\
w/o encoder layer & 77.3 & 81.9 & 66.9 \\
\bottomrule
\end{tabular}%
}
\caption{
Core component ablations on the \model{} framework. Results are averaged over five runs. Shading marks the default setting. Boldface indicates the highest score in each column.
}
\label{tab:component_ablation}

\end{table}

\paragraph{Ablation on the training objective for AdaMem.}
Table~\ref{tab:training_ablation} evaluates the training objective used
to optimize AdaMem. The first block compares alternative training
methods, while the second examines the contribution of individual
elements of SV-GRPO. Results are reported on AIME-25 and MMLU-Pro
using \(\mathrm{avg@}64\), and on LiveCodeBench v5 using
\(\mathrm{pass@}1\).

Among the methods in the first block, SV-GRPO (full) achieves the
highest score on all three benchmarks. Compared with the strongest
alternative in each column, it improves AIME-25 by \(2.3\)
percentage points over GDPO, MMLU-Pro by \(3.2\) points over GDPO,
and LiveCodeBench v5 by \(2.5\) points over GRPO. The results also
show that no single conventional training method leads across all
three tasks: GDPO performs best among these alternatives on AIME-25
and MMLU-Pro, whereas GRPO performs best on LiveCodeBench v5.
Overall, the comparison indicates that the complete SV-GRPO objective
is effective across the different evaluation settings considered
here.

The second block assesses the contribution of the self-verification
reward, diversity reward, success gating, component-wise advantage
normalization and aggregation strategy, adaptive weighting, and EMA
smoothing. Removing
any one of these elements lowers the score on all three benchmarks
relative to the full method. The largest decline on MMLU-Pro occurs
when the self-verification reward is removed, with a decrease of
\(2.3\) points; its removal also lowers AIME-25 and LiveCodeBench v5
by \(1.6\) points on each. Removing the diversity reward results in
smaller, but consistent, reductions of \(0.7\), \(0.6\), and
\(0.8\) points, respectively. The decline when success gating is
removed suggests that the self-verification signal benefits from
being conditioned on task success, rather than being applied
independently of the outcome.

The two weighting-related comparisons also support the design of
SV-GRPO. Replacing component-wise advantage normalization with
scalarize-then-normalize reduces scores by \(1.4\) points on AIME-25,
\(1.2\) on MMLU-Pro, and \(0.9\) on LiveCodeBench v5. Using fixed
weights (\(\gamma=0\)) instead of adaptive weights produces respective
declines of \(1.1\), \(1.5\), and \(0.3\) points. Removing EMA
smoothing leads to further decreases of \(0.6\), \(0.9\), and
\(0.5\) points. These comparisons are consistent with component-wise
advantage normalization, adaptive weighting, and smoothing each
contributing to
the performance of the full objective. Since the table reports
five-run averages without dispersion estimates, the differences are
descriptive and should not be interpreted as tests of statistical
significance.

\begin{table}[!htbp]
\centering
\setlength{\tabcolsep}{10.0pt}
\renewcommand{\arraystretch}{1.17}
\resizebox{0.94\linewidth}{!}{%
\begin{tabular}{lccc}
\toprule
\multirow{2}*{\textbf{Method }} & AIME-25 & MMLU-Pro & LiveCodeBench v5 \\
& \(\mathrm{avg@}64\) & \(\mathrm{avg@}64\) & \(\mathrm{pass@}1\) \\
\midrule
\multicolumn{4}{c}{\textbf{\emph{Group 1: other training methods }}} \\
\midrule
SFT & 75.3 & 79.4 & 65.0 \\
PPO & 75.6 & 79.2 & 65.6 \\
REINFORCE & 74.9 & 78.8 & 65.4 \\
GRPO & 76.1 & 79.9 & 66.2 \\
GDPO & 76.5 & 80.5 & 65.8 \\
\midrule
\multicolumn{4}{c}{\textbf{\emph{Group 2: ablations of our SV-GRPO method}}} \\
\midrule
SV-GRPO (full) & \textbf{78.8} & \textbf{83.7} & \textbf{68.7} \\
w/o self-verification reward & 77.2 & 81.4 & 67.1 \\
w/o diversity reward & 78.1 & 83.1 & 67.9 \\
w/o success gating & 77.5 & 82.6 & 68.0 \\
Scalarize-then-normalize & 77.4 & 82.5 & 67.8 \\
Fixed reward weights ($\gamma=0$) & 77.7 & 82.2 & 68.4 \\
w/o EMA smoothing & 78.2 & 82.8 & 68.2 \\
\bottomrule
\end{tabular}%
}
\caption{Ablation of alternative training methods and SV-GRPO components. SFT denotes supervised fine-tuning. Results are averaged over five runs. Boldface indicates the highest score in each column.}
\label{tab:training_ablation}
\end{table}

\paragraph{Ablation on the embedder model $E(\cdot)$.}
Table~\ref{tab:ablation_embedder} compares six frozen embedder
configurations while keeping the remainder of the framework fixed.
Across these choices, performance varies within a relatively narrow
range: by \(1.4\) percentage points on AIME-25, \(0.9\) points on
MMLU-Pro, and \(0.8\) points on LiveCodeBench v5. The results
therefore suggest that the selector performs consistently across
different embedding models, although the choice of embedder still
affects the scores.

BGE-base-en provides the strongest overall balance in this
comparison, attaining the highest MMLU-Pro score
(\(83.7\%\)) and tying BGE-large-en on LiveCodeBench v5
(\(68.7\%\)). BGE-large-en achieves the highest AIME-25 score
(\(78.9\%\)), but improves on BGE-base-en by only \(0.1\)
percentage points on that benchmark and scores \(0.2\) points lower
on MMLU-Pro. The comparison thus shows no uniform benefit from
increasing embedder size. A larger model may offer a small gain on
some tasks, but can also increase the cost of embedding computation.
Because candidate representations can be precomputed and reused,
this trade-off primarily concerns the online encoding of each query
and the offline construction of the memory index. The table reports
task performance rather than latency; BGE-base-en is retained as the
default because it achieves competitive results across all three
benchmarks without relying on the larger model.

\begin{table}[!htbp]
\centering
\setlength{\tabcolsep}{11.0pt}
\renewcommand{\arraystretch}{1.17}
\resizebox{0.84\linewidth}{!}{%
\begin{tabular}{lccc}
\toprule
\multirow{2}{*}{\textbf{Embedder}} & AIME-25 & MMLU-Pro & LiveCodeBench v5 \\
& \(\mathrm{avg@}64\) & \(\mathrm{avg@}64\) & \(\mathrm{pass@}1\) \\
\midrule
\texttt{all-mpnet-base-v2} & 77.5 & 82.8 & 67.9 \\
Contriever & 77.8 & 83.0 & 68.1 \\
GTE-base & 78.1 & 83.1 & 68.3 \\
GTE-large & 78.3 & 83.4 & 68.5 \\
\rowcolor{gray!15}
BGE-base-en & 78.8 & \textbf{83.7} & \textbf{68.7} \\
BGE-large-en & \textbf{78.9} & 83.5 & 68.7 \\
\bottomrule
\end{tabular}%
}
\caption{Ablation on the embedder model $E(\cdot)$. Shading marks the default setting. Boldface indicates the highest score in each column. }
\label{tab:ablation_embedder}
\end{table}

\paragraph{Hyperparameter sensitivity.}
Table~\ref{tab:ablation_hyperparams} examines the sensitivity of
AdaMem to the candidate-pool size and the number of selected memories.
For the candidate pool, increasing its size from 64 to 256 yields
nearly unchanged performance: the scores are identical on MMLU-Pro,
while AIME-25 and LiveCodeBench v5 differ by only \(0.1\)
percentage points. In contrast, reducing the pool to 32 or 16
consistently lowers performance across all three benchmarks. This
pattern suggests that a pool of 64 candidates provides sufficient
coverage in these experiments, whereas a smaller pool may exclude
useful memories; expanding the pool beyond 64 brings no clear
additional benefit.

The results for the number of selected memories are not monotonic.
Selecting only two memories reduces all three scores relative to the
default of four. Selecting 8 or 16 memories yields comparable results,
but neither setting improves every benchmark: 16 memories achieves
the highest scores on MMLU-Pro and LiveCodeBench v5, while its AIME-25 score is \(0.5\) percentage points below that of four memories.
Overall, selecting four memories offers a competitive balance across
the benchmarks, while using more memories does not produce a uniform
performance gain. These results support the default settings of a
64-item candidate pool and four selected memories for the evaluated
tasks.

\begin{table}[!htbp]
\centering
\setlength{\tabcolsep}{6.0pt}
\renewcommand{\arraystretch}{1.17}
\resizebox{1.00\linewidth}{!}{%
\begin{tabular}{llccc}
\toprule
\multirow{2}{*}{Hyper-parameter} & \multirow{2}{*}{Value} & AIME-25 & MMLU-Pro & LiveCodeBench v5 \\
& & \(\mathrm{avg@}64\) & \(\mathrm{avg@}64\) & \(\mathrm{pass@}1\) \\
\midrule
\multirow{4}{*}{Candidate-pool size} & 256 & 78.7 & 83.7 & 68.6 \\
& \cellcolor{gray!15}64 & \cellcolor{gray!15}78.8 & \cellcolor{gray!15}83.7 & \cellcolor{gray!15} 68.7 \\
 & 32 & 78.4 & 83.1 & 67.9 \\
 & 16 & 77.4 & 82.2 & 67.0 \\
 \midrule
\multirow{4}{*}{Number of selected memories \(k_{\mathrm{sel}}\)} & 16 & 78.3 & 83.8 & 69.1 \\
 & 8 & 78.6 & 83.5 & 68.7 \\
 & \cellcolor{gray!15}4 & \cellcolor{gray!15}78.8 & \cellcolor{gray!15}83.7 & \cellcolor{gray!15} 68.7 \\
 & 2 & 77.9 & 82.8 & 67.9 \\

\bottomrule
\end{tabular}%
}
\caption{Sensitivity to the candidate-pool size and the number of selected memories. Scores are reported as percentages; shading indicates the default setting. }
\label{tab:ablation_hyperparams}
\end{table}

\FloatBarrier
\section{Discussion}

\paragraph{Implications of memory selection and ordering.}
The results suggest that memory use is better viewed as constructing
a useful context than as retrieving individually similar entries.
Across the evaluated benchmarks, AdaMem outperforms the listed
retrieval and memory-selection baselines, while the ablations show
performance drops when sequential decoding is removed or the selected
memories are shuffled. These findings are consistent with the idea
that both the contents of the selected set and their presentation
order can affect how a frozen LLM agent uses its context. They do not,
however, imply that ordering has the same importance for every task:
its effect may depend on the task, the memory contents, and the
backbone model.

\paragraph{Training signals and adaptive weighting.}
The training-objective ablations show that the full SV-GRPO
configuration achieves the strongest reported results among the
tested alternatives. Removing individual reward components or
replacing component-wise advantage normalization and adaptive weighting with
the tested alternatives is associated with lower scores. One
interpretation is that task success aligns selection with the
downstream objective, while the diversity reward discourages
redundant selections and the success-gated self-verification reward
provides an additional signal for distinguishing successful
trajectories. The adaptive weighting rule responds to within-group
reward variation, however, rather than directly estimating whether
an objective is being satisfied or how difficult the task is. Low
variation can occur when a reward is consistently high or
consistently low. The adaptive weights should therefore be understood
as a way to adjust the relative contribution of reward components
based on observed rollout variation, not as a direct estimate of
objective importance. Since the ablation results are five-run
averages without dispersion estimates, the observed differences are
descriptive and do not establish statistical significance.

\paragraph{Context budget and practical configuration.}
The hyperparameter analysis indicates that the candidate-pool size
and the number of selected memories affect performance differently.
Increasing the pool from 64 to 256 produces nearly unchanged scores
in the reported experiments, whereas reducing it to 32 or 16 lowers
performance on all three benchmarks. This suggests that 64 candidates
provide a useful balance between candidate coverage and selection
scope under the evaluated settings; it does not establish that larger
pools are unnecessary with other retrievers or memory banks. The
effect of the number of selected memories is less uniform. Selecting four
memories gives competitive results across all three benchmarks, while
selecting 16 yields slightly higher scores on MMLU-Pro and
LiveCodeBench v5 but a lower score on AIME-25. Thus, four memories
are a reasonable default across these tasks, rather than a
universally optimal choice. In practical deployments, this choice
should also account for the token cost of the memories and the
available context budget; the reported experiments do not directly
measure that cost or end-to-end latency.

\paragraph{Limitations and future directions.}
AdaMem selects from a candidate pool supplied by a fixed retriever,
so it cannot use relevant memories that retrieval fails to include.
Jointly improving retrieval and selection is therefore a natural
direction for future work. In addition, the diversity reward is
computed from embedding similarity and is only a proxy for useful
complementarity: semantically different memories are not necessarily
helpful together, while similar memories may contain distinct
task-relevant details. The self-verification score likewise measures
relative selector likelihood, not the probability that a selected
sequence will lead to a correct answer; success gating constrains its
contribution but does not make it a calibrated quality estimate.
Training also requires downstream rollouts from the frozen agent to
evaluate sampled selections, which may be costly for large backbones.
Finally, the evaluation covers a finite set of tasks and models, and
some reported ablations do not include variability estimates.
Future work could explore task-aware measures of memory
complementarity, more efficient rollout or reward-estimation
strategies, and broader evaluations across memory banks, tasks, and
agent architectures.

\section{Conclusion}

This work addressed the problem of reusing agent experience under a
limited context budget. Rather than treating memory access as
similarity-based retrieval alone, we formulated memory use as selecting
and ordering a compact sequence of entries for a frozen LLM agent. We
introduced AdaMem, which retrieves a query-specific candidate pool and
uses a trainable Transformer pointer policy to choose distinct memories
and determine their presentation order. To train this policy from
downstream outcomes, we also proposed SV-GRPO, which combines
task-success, diversity,
and success-gated self-verification rewards. SV-GRPO applies
component-wise advantage normalization and adaptively adjusts their relative weights
according to smoothed within-group reward variation, while preserving
the sum of the baseline weights \(\sum_k w_k^0\).

Experiments across seven benchmarks show that AdaMem performs
consistently across interactive tasks, question decomposition, logical
and mathematical reasoning, knowledge-intensive questions, and code
generation. With Qwen3-32B-Instruct, it achieves the highest score
among the evaluated methods on all seven benchmarks. It also
outperforms the listed comparison methods on AIME-25, MMLU-Pro, and
LiveCodeBench v5 with Phi-4-reasoning and Mistral-Nemo backbones.
Ablation studies indicate that sequential decoding and memory order
both contribute to performance, and that the components of SV-GRPO
provide complementary training signals. These findings suggest that
learning which memories to use and how to arrange them can improve
agent performance beyond retrieving individually similar entries.

\Needspace{9\baselineskip}
\section*{Declaration of Interest}

The authors of this paper declare that there are no conflicts of interest regarding the research, authorship, and publication of this work. We confirm that:
\begin{itemize}
\item We have no financial or personal relationships with individuals or organizations that could inappropriately influence our work.
\item There is no involvement of any third party or organization that may have influenced the content or decision to publish this paper.
\item We have not received any financial support or grants that could pose a conflict of interest in relation to this research.
\end{itemize}

We affirm that this manuscript is an original work and has not been published previously, in part or in whole, nor is it currently being considered for publication elsewhere. Should any potential conflicts of interest arise in the future, we are committed to disclosing them promptly.

\section*{Declaration of generative AI in scientific writing}

During the preparation of this work, AI-assisted tools were used to support language polishing, grammar correction, and improvement of the clarity and readability of the text. The AI assistants were not used to generate original research ideas, perform data analysis, draw conclusions, or replace the authors' own critical thinking and academic judgment. All AI-generated suggestions were carefully reviewed, revised, and verified by the authors. The authors take full responsibility for the accuracy, integrity, and originality of the content presented in this work.

%

\bibliographystyle{abbrvnat}
\bibliography{references}
\end{document}